\documentclass{trbunofficial}

\usepackage{booktabs}
\usepackage{multirow}
\usepackage{tikz}
\usetikzlibrary{arrows.meta,positioning}

\begin{document}

\title{How Much Annotation Does Automatic Road Condition Scoring Need? A Compact Action-Camera Dataset and Kilometer-Level Validation of the Brazilian Maintenance Condition Index}

\TRBauthor{R\'egis D\'esir\'e Philippe De Bel}{Concession\'aria Nova Rota do Oeste}{regisphilippe@rotadooeste.com.br}[Cuiab\'a, MT, Brazil]
\TRBauthor{Paulo Eduardo Palma Baptista}{Concession\'aria Nova Rota do Oeste}{padupb@gmail.com}[Cuiab\'a, MT, Brazil]
\TRBauthor{Rheno Batista Tormin Filho}{Concession\'aria Nova Rota do Oeste}{rheno@rotadooeste.com.br}[Cuiab\'a, MT, Brazil]
\TRBauthor{Kethelen Amanda da Silva dos Santos}{Concession\'aria Nova Rota do Oeste}{kethelensantos@rotadooeste.com.br}[Cuiab\'a, MT, Brazil]
\TRBauthor{Victor Israel Anchieta de Medeiros}{Concession\'aria Nova Rota do Oeste}{victormedeiros@rotadooeste.com.br}[Cuiab\'a, MT, Brazil]
\TRBauthor{Mateus Reis Santos}{Concession\'aria Nova Rota do Oeste}{mateussantos@rotadooeste.com.br}[Cuiab\'a, MT, Brazil]
\TRBauthor{Josiel Loureiro de Moraes}{Concession\'aria Nova Rota do Oeste}{josielmoraes@rotadooeste.com.br}[Cuiab\'a, MT, Brazil]
\TRBauthor{Ruan Louzada Saturnino da Silva}{Concession\'aria Nova Rota do Oeste}{ruanlouzada@rotadooeste.com.br}[Cuiab\'a, MT, Brazil]
\TRBauthor{Steferson Ryan Ven\^{a}ncio Barbosa Ferreira}{Federal University of Mato Grosso (UFMT)}{steferson.ferreira@sou.ufmt.br}[Cuiab\'a, MT, Brazil]
\TRBauthor*{Raoni Florentino da Silva Teixeira}{Federal University of Mato Grosso (UFMT)}{raoni.teixeira@ufmt.br}[Cuiab\'a, MT, Brazil][0000-0002-9851-6018]
\AuthorHeaders{De Bel et al.}

\maketitle

\section{Abstract}
\noindent\textbf{Objectives:}~Brazil's federal highway agency rates every kilometer of its paved network with the Maintenance Condition Index (ICM), which can now be surveyed with roof-mounted action cameras. We ask how much annotated imagery an automatic system needs to reproduce the kilometer-level pavement component of the index.

\hfill\break%
\noindent\textbf{Methods:}~We built a compact dataset from action-camera surveys of one concession highway, split by recording. We trained pothole and patch detectors and a crack segmentation model on nested subsets of 500 to 34,316 images. We chose the training-set size using a rule fixed in advance. Following road-damage challenge solutions, the detector fuses two YOLO26 models and a detection transformer. Detections are counted per kilometer with a geometric counting band, and the index is compared with manual annotation on 41 held-out kilometers.

\hfill\break%
\noindent\textbf{Findings:}~Detection accuracy rose by about five AP50 points per doubling of the training set up to 8,000 images and then gained little (mean mAP50 over three seeds 0.642 with 8,000 images, 0.651 with all 34,316); crack segmentation stopped improving at about 2,000 images (mask AP50 near 0.50). The ensemble reached mAP50 0.678, compared with 0.637 for the best single model (95\% CI of the gain: +0.023 to +0.072). Per kilometer, the pavement index differed from the annotation by 6.6 points on average, and the condition class matched in 88\% of 41 held-out kilometers (weighted kappa 0.75), after a post hoc correction for the counting region.

\hfill\break%
\noindent\textbf{Novelty:}~The study quantifies the annotation effort needed for an agency index and validates the index per kilometer rather than per image.

\hfill\break%
\noindent\textbf{Practical Applications:}~A few thousand annotated frames from an agency's own surveys are enough to train a system that pre-fills ICM surveys for the human review the 2025 resolution foresees. The selected training subset and the test set are publicly released.

\newpage

\section{Introduction}\label{sec:intro}
Network-level pavement condition surveys are needed to plan maintenance, but instrumented survey vehicles are expensive and visual surveys are slow and subjective \citep{koch2015,ragnoli2018}. Brazil's National Department of Transport Infrastructure (DNIT) rates its federal network with the Maintenance Condition Index (ICM). This simple index combines counts of potholes and patches, the extent of cracking, and roadside conservation items for each kilometer. Resolution 6/2025-DIR \citep{dnit2025} updated the method and explicitly allows the survey to be filmed with an action camera mounted on the roof of an ordinary vehicle, with machine-learning detection followed by human review.

Deep-learning road damage detection has advanced quickly since public datasets became available \citep{maeda2018,arya2021,arya2022rdd}, and challenge results are reported as image-level detection metrics such as mean average precision (mAP) or F1 \citep{arya2022crddc}. Two questions matter more to an agency that wants to adopt such a system. First, how much of its own imagery must be annotated? Public datasets come from other countries, cameras, and pavement types, and annotation is the main cost of a new deployment. Second, does the system reproduce the index that the agency actually uses? A maintenance index is computed from counts and areas per kilometer and binned into a few condition classes, so a detector can score well per image and still produce the wrong condition class. Few studies validate the index at the road-section level \citep{majidifard2020}.

This paper addresses both questions for the pavement component of the ICM. The contributions are:
\begin{enumerate}
  \item a compact dataset of action-camera frames from routine surveys, split by recording, and a learning curve that shows how detection and segmentation accuracy grow with the number of annotated images;
  \item a detector ensemble, following the strategy of road-damage challenge winners, trained on a training-set size chosen by a rule fixed before the results were seen;
  \item a kilometer-level validation on 41 held-out kilometers, with confidence intervals by recording, using a geometric counting band that turns frame detections into counts per kilometer without tracking.
\end{enumerate}

\section{Background}\label{sec:background}
\subsection{The Maintenance Condition Index}
Under Resolution 6/2025-DIR \citep{dnit2025}, the ICM of each kilometer is
\begin{align}
  \mathrm{ICM} &= 0.7\,\mathrm{IP} + 0.3\,\mathrm{IC},\\
  \mathrm{IP}  &= 50\,P_\mathrm{pothole} + 30\,P_\mathrm{patch} + 20\,P_\mathrm{crack},
\end{align}
where IP is the pavement index, IC is the conservation index (vegetation clearing, drainage, vertical and horizontal signage), and each $P$ takes the values 0, 0.25, 0.5 or 1 for the levels good, fair, poor and very poor. Potholes and patches are counted per kilometer, with levels 0, 1--2, 3--5 and more than 5; cracking is the percentage of cracked area, with levels 0, below 10\%, 10\% to below 50\%, and 50\% or more. An index below 30 is good, below 50 is fair, below 70 is poor, and 70 or more is very poor. Because each component has only four levels and the limits are close to zero for potholes and patches, an error of one or two objects per kilometer can change the condition class. This paper addresses the IP; the IC is left for future work (see Limitations).

\subsection{Related Work}
Early pothole detection relied on hand-crafted image features \citep{koch2011}. Convolutional detectors trained on smartphone images from Japan \citep{maeda2018} were followed by multi-country datasets and challenges \citep{arya2021,arya2022rdd,arya2022crddc}. The best challenge entries combined several detectors, often of different families and with test-time augmentation, and fused their boxes \citep{arya2022crddc,solovyev2021}. Cracks are often segmented at the pixel level rather than boxed, which provides a direct area estimate \citep{mei2020}. Several studies derive condition indices from detections \citep{majidifard2020}. Still, they usually validate the detector on images rather than the index on road sections, and rarely report how much annotation was needed.

How much training data a detector needs has been studied mostly for general image recognition, where accuracy grows roughly with the logarithm of the data size, or as a power law, over several orders of magnitude \citep{sun2017,hestness2017}. For road damage, the evidence is thinner. \citet{arya2020transfer} trained detectors on 2,000 to 10,000 Japanese smartphone images and found F1 still rising at 10,000 images for all four damage classes, although not monotonically for every class, and data scarcity for rare classes such as potholes has been addressed with synthetic images \citep{maeda2021gan}. These studies count images from public smartphone datasets; we measure the curve on an agency's own survey imagery, using its index classes, and use it to decide how much to annotate.

Section-level indices have been derived from detections, for example, the ASTM D6433 pavement condition index from crack detection and width estimation \citep{ibragimov2024,astm6433} or a new index from wide-view images \citep{majidifard2020}, but these works validate the detector and the measurements per image rather than the index per road section against an independent rating. In Brazil, DNIT computes the ICM with the DNIT-ICM software, developed by the Transport and Logistics Laboratory of the Federal University of Santa Catarina, which detects the index elements in survey video with neural networks, followed by manual removal of false positives; the agency reports an accuracy of 90--95\% \citep{dnit2024ia}, but we found no peer-reviewed evaluation of the per-kilometer index, nor of how much annotated imagery such a system requires.

\section{Data}\label{sec:data}
\subsection{Survey Imagery and Annotation}
\begin{figure}[htbp]
  \centering
  \includegraphics[width=0.6\linewidth]{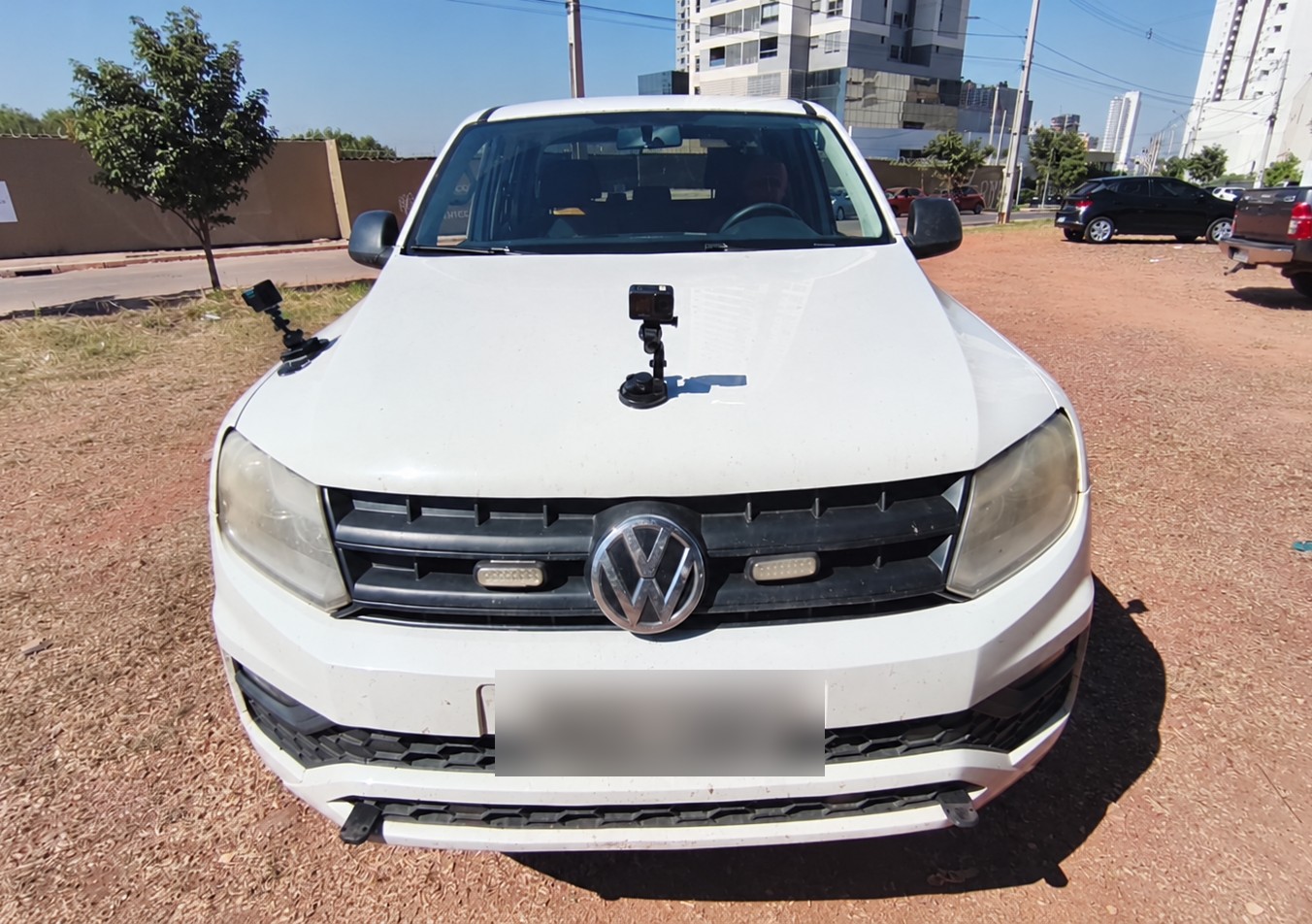}
  \caption{Survey vehicle with the action cameras on the hood. The centered, forward-facing camera provides all images used in this study; the right-side camera is used for roadside items and is not used here.}\label{fig:camera}
\end{figure}

All images come from action-camera surveys carried out between February 2025 and August 2026 by the Nova Rota do Oeste concession, in several survey campaigns including test runs, along the 855\,km of BR-163 in the state of Mato Grosso operated by the concession, complemented by stretches of BR-364/MT and the state highways MT-010 and MT-140; some recordings continued through city streets of Cuiab\'a and V\'arzea Grande (about 2\% of the released frames). A GoPro Hero 13 Black was fixed to the hood of a pickup truck (the resolution places the camera on the roof; the hood mount gives a similar forward view at a lower height), centered, about 1.22\,m above the road, pointing forward and tilted 22$^\circ$ down, recording at 1920$\times$1080 pixels and 240 frames per second with the Linear digital lens, horizon lock and electronic stabilization off and a 1/1440\,s shutter. A written survey manual fixed the operating conditions: daylight only (from 1.5\,h after sunrise to 2\,h before sunset), no rain, fog, smoke or wet pavement, a speed of 60--80\,km/h in the rightmost lane where possible, and at least 10\,m to the vehicle ahead (Figure~\ref{fig:camera}). Frames extracted from the videos approximately every 5\,m of travel, using the camera's GPS track, were annotated in CVAT by seven undergraduate students hired as interns by the concession, who received 40\,h of training in the annotation criteria and worked in the same room as a pavement engineer of the concession, who answered their questions, in annotation jobs that a pavement engineer of the concession afterward reviewed; only frames from jobs that passed review were used (18,631 frames from unreviewed jobs were discarded). Potholes (four labels in the annotation guide, merged) and patches were annotated as boxes or polygons, which were converted to boxes. Cracking (isolated cracks and alligator cracking, merged) was annotated as polygons; one annotation project in which cracks were drawn as boxes was used only for detection. A continuous patched stretch is a single object, and distant objects are also marked. The same video frame annotated in two projects (3,514 frames, for example, a contrast-enhanced copy) was kept once.

\subsection{Compact Dataset}
We split the frames into training, validation, and test sets by recording, so near-identical consecutive frames never fall on both sides of a split. A greedy assignment targeted 75/10/15\% of the frames and spread the recordings with potholes, which are rare, over the three sets. We removed frames that were near-duplicates of the kilometer-level test set (30 frames, 16$\times$16 difference hash). Table~\ref{tab:data} summarizes the result. For the learning curve, we further sampled the training set into nested subsets of 500, 1,000, 2,000, 4,000, and 8,000 images with a fixed seed, each contained in the next. The 8,000-image training subset, the validation sample, and the test set are publicly released (see Data and Code Availability).

\begin{table}[!ht]
  \caption{Compact Dataset (Images, Recordings and Objects per Split)}\label{tab:data}
  \begin{center}
  \small
  \begin{tabular}{llrrrrr}
    \toprule
    Task & Split & Images & Recordings & Potholes & Patches & Negatives \\
    \midrule
    \multirow{3}{*}{Detection} & Train & 34,316 & 135 & 2,053 & 25,955 & 14,003 \\
     & Validation & 4,529 & 29 & 274 & 2,060 & 2,866 \\
     & Test & 6,907 & 24 & 411 & 4,132 & 3,213 \\
    \midrule
     & & & & \multicolumn{2}{c}{Crack polygons} & \\
    \multirow{3}{*}{Crack segmentation} & Train & 11,306 & 85 & \multicolumn{2}{c}{11,530} & 5,411 \\
     & Validation & 2,348 & 22 & \multicolumn{2}{c}{2,809} & 1,001 \\
     & Test & 1,824 & 12 & \multicolumn{2}{c}{2,325} & 541 \\
    \bottomrule
    \multicolumn{7}{l}{\footnotesize Negatives: images without any object of the task. Split by recording (GoPro video).}
  \end{tabular}
  \end{center}
\end{table}

\subsection{Kilometer-Level Test Set}
The kilometer-level test consists of ten other survey recordings of the concession network, covering BR-364/MT from km 503 to km 541 in both directions, never used for training or tuning. We extracted one frontal frame every 5\,m of travel using the camera's GPS track, yielding 10,206 frames of 1920$\times$1080 pixels, and an annotator marked potholes, patches, and cracks in every frame using the same criteria. We divided each recording into 200-frame kilometers; partial kilometers shorter than 100 frames were discarded, and the remaining partial kilometers were scaled to 1\,km. We removed five kilometers containing near-duplicates of training frames, and reserved one recording (5\,km) as a development set for choosing counting rules. The remaining 41\,km across nine recordings form the test set: 31 kilometers are in good condition by annotation, 9 fair, and 1 poor, with only 8 potholes, a mean of 4.4 patches per kilometer, and a mean cracked area of 1.8\%.

\section{Methods}\label{sec:methods}
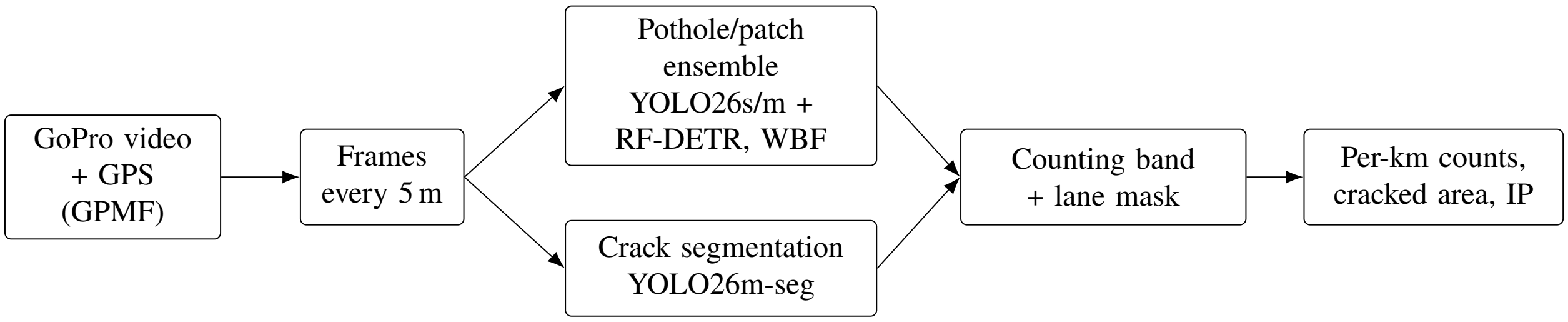
\begin{figure}[htbp]
  \centering
  \resizebox{\linewidth}{!}{%
  \begin{tikzpicture}[every node/.style={font=\footnotesize},
      box/.style={draw, rounded corners=2pt, align=center, minimum height=11mm, text width=#1},
      box/.default=22mm, arr/.style={-{Latex[length=2mm]}}]
    \node[box] (v) at (0,0) {GoPro video\\+ GPS (GPMF)};
    \node[box=16mm] (f) at (3.1,0) {Frames\\every 5\,m};
    \node[box=33mm] (p) at (7.0,1.05) {Pothole/patch ensemble\\YOLO26s/m + RF-DETR, WBF};
    \node[box=33mm] (c) at (7.0,-1.05) {Crack segmentation\\YOLO26m-seg};
    \node[box=30mm] (b) at (11.4,0) {Counting band\\+ lane mask};
    \node[box=27mm] (k) at (15.2,0) {Per-km counts,\\cracked area, IP};
    \draw[arr] (v) -- (f);
    \draw[arr] (f.east) -- (p.west); \draw[arr] (f.east) -- (c.west);
    \draw[arr] (p.east) -- (b.west); \draw[arr] (c.east) -- (b.west);
    \draw[arr] (b) -- (k);
  \end{tikzpicture}}
  \caption{Processing chain from action-camera video to the pavement index per kilometer.}\label{fig:pipeline}
\end{figure}

Figure~\ref{fig:pipeline} shows the processing chain. The models run on single frames; a counting band then aggregates detections along the road.

\subsection{Learning Curve}
To measure how accuracy depends on annotation volume, we trained a YOLO26m detector (potholes and patches) and a YOLO26m-seg model (cracks) \citep{ultralytics}, both initialized from COCO weights, on each nested subset and the full training set. All runs used 1024-pixel input, batch size 8, cosine learning-rate decay, horizontal flips and mosaic augmentation (off in the last 10 epochs), no rotation or perspective augmentation, and the same seed. To give small subsets enough updates without spending days on the large ones, each run had a budget of about 150,000 image presentations: $150{,}000/N$ epochs for $N$ images, limited to 25--100 epochs. Early stopping (patience 20) and checkpoint selection used a fixed sample of 1,000 validation images. We evaluated every run on the full test split.

Before training, we fixed the rule that chooses the training-set size for the final models: the smallest $N$ whose detection mAP50 on the test split is within 0.01 of the best value on the curve. This rule favors small datasets, in line with the study's aim, and is applied jointly to both classes.

\subsection{Detector Ensemble}
Following the ensembling strategy of the road-damage detection challenges \citep{arya2022crddc}, the final detector fuses three models trained on the chosen subset: YOLO26 small and medium at 1024 pixels and RF-DETR Medium \citep{rfdetr}, a detection transformer, at 704 pixels. Combining two model families is intended to reduce error correlation compared with several variants of one family. We also run each model on the horizontally flipped frame (test-time augmentation), and we fuse all predictions using weighted box fusion \citep{solovyev2021}. We choose the fusion parameters and the confidence threshold for each class on the 1,000 validation images and apply them unchanged to the test split. RF-DETR was trained for 12 epochs (about 100,000 image presentations, the lower limit of its schedule) with its default settings; WBF used an IoU of 0.55 and equal model weights.

\textit{Cracks.} Because the index uses cracked area, cracks are segmented rather than boxed, with a YOLO26m-seg model trained on 2,000 images; the size was selected using the same rule applied to mask AP50 (0.496, within 0.01 of the best, 0.499). Box fusion does not apply to masks, so we do not use a crack ensemble.

\subsection{Counting Band}
Frames taken every 5\,m overlap: a pothole is visible in several consecutive frames. The counting band counts each object in exactly one frame without tracking. On a flat road seen by a fixed camera, the image row $y$ of a road point at distance $Z$ satisfies
\begin{equation}
  y - y_h = \frac{k}{Z},
\end{equation}
where $y_h$ is the horizon row and $k$ is the product of focal length and camera height. A road point that appears at row $y_1$ in one frame appears at row $y_2$ in the next, with $Z_2 = Z_1 - d$ and $d = 5$\,m, so
\begin{equation}
  \frac{1}{y_1 - y_h} - \frac{1}{y_2 - y_h} = \frac{d}{k}.
\end{equation}
We estimated $y_h$ and $k$ for each recording from pairs of rows of the same annotated object (bottom edge of a box) in consecutive frames, by a grid search over $y_h$ with the median of $d/k$ and a median-relative-residual criterion. Recordings with fewer than 25 pairs used a joint calibration (296 pairs).

The counting band is the image strip between the near row $y_n = 0.92\,h$, just above the vehicle hood, and the far row $y_f$ whose road distance is exactly $d$ beyond it: $y_f = y_h + k/(k/(y_n - y_h) + d)$. Every road point crosses the band in exactly one frame, so an object is counted when the bottom edge of its box falls in the band. For the joint calibration, the band covers 2.5--7.5\,m ahead of the camera. A trapezoidal mask restricts counts to the surveyed lane, as the resolution requires filming the rightmost lane.

For cracks, the cracked-area percentage per kilometer is the weighted sum of crack pixels inside the band and lane mask, divided by the weighted area of the band. Each row is weighted by the road area one pixel covers, which grows as $Z^3$ (the longitudinal extent of a pixel grows as $Z^2/k$ and its lateral extent as $Z$).

\subsection{Counting Rules}
We count detections using the confidence threshold for each class chosen on the validation split (Table~\ref{tab:det}); on the validation images, these thresholds yield predicted counts within 3\% of the annotated counts for both classes. We set a model crack area below 1.65\% per kilometer to zero. This value is the 95th percentile of the cracked area produced by the segmentation model on simulated kilometers of 200 frames drawn from the 1,542 crack-free validation and test frames of the compact dataset, so it removes background noise without using the kilometer-level test frames.

A two-frame confirmation, in which an object is counted only if a detection of the same class exists in the previous frame where the geometry predicts it (5\,m farther away), was considered to suppress isolated false positives. With the ensemble, confirmation removed every pothole on the development recording (0 against 0.4 annotated per kilometer), while counting without confirmation matched the annotation exactly (0.4). Following the protocol, no confirmation is applied to either class.

One decision was made after inspecting errors on the test set and is reported as such. The lane mask originally extended to the left image border and, on two-lane roads, included part of the opposite lane, where the test annotation marks almost no objects: 108 of the 354 patches counted by the model inside the mask, but only 9 of the 228 annotated, had their bottom center in the left 30\% of the image. We narrowed the mask so its left edge follows the center line (from $x = 0.22\,w$ at the near row to $0.40\,w$ at $y = 0.43\,h$). In the development recording, the narrower mask also brought the patch count closer to the annotation (1.0 vs. 2.8 per kilometer; annotation 0.4). We report results with the original mask and the confirmation variants alongside the final rule (Table~\ref{tab:km}). The resolution counts patches longer than 20\,m as resurfacing, not as patches; this rule is not applied here because a single frame does not show patch length, and in both the annotation and the counting, a continuous patched stretch is one object.

\subsection{Metrics}
Detectors were evaluated per image using AP50 and F1 at IoU 0.5, with the threshold chosen on validation. The system was evaluated per kilometer by the mean absolute error (MAE) and bias of the IP, the Pearson correlation of each component, the share of kilometers with the same level for each component and the same IP condition class, and the linearly weighted Cohen's kappa of the condition class \citep{cohen1968}. Kilometers of the same recording are correlated, so 95\% confidence intervals were computed by a bootstrap that resamples whole recordings (2,000 replicates) \citep{efron1993}.

\section{Results}\label{sec:results}
\subsection{Learning Curve}
\begin{figure}[htbp]
  \centering
  \includegraphics[width=\linewidth]{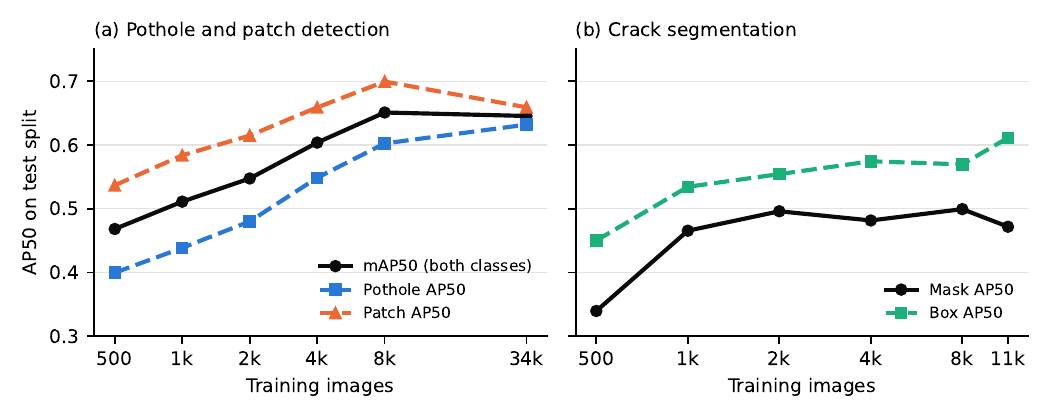}
  \caption{Learning curves on the test split: (a) detection AP50 by class and mAP50; (b) crack segmentation, mask AP50 and AP50 of the boxes around the masks. Horizontal axis in log scale.}\label{fig:curve}
\end{figure}

Table~\ref{tab:curve} and Figure~\ref{fig:curve} show the learning curves. Detection mAP50 rose by about five points per doubling of the training set, from 0.468 with 500 images to 0.651 with 8,000, and then stopped improving: with all 34,316 images it was 0.645. To check whether this plateau exceeds run-to-run variation, we trained both sizes with two more seeds (same images, different initialization of the detection head and data order). Over three seeds, mAP50 was 0.642 (range 0.631--0.651) with 8,000 images and 0.651 (0.645--0.656) with 34,316: a gain of 0.009, smaller than the range across seeds at 8,000 images. The two classes behaved differently at the top of the curve. Pothole AP50 improved with the full set in every seed (mean 0.588 to 0.630; the worst full-set run, 0.621, beat the best 8,000-image run, 0.602), while patch AP50 fell (mean 0.696 to 0.671). Potholes are rare (496 in the 8,000-image subset) and benefit from every additional example; patches are plentiful, and the full set adds mostly patches from the same roads, with fewer epochs under the fixed budget (25 epochs in both cases, the lower limit). The pre-specified rule selects $N = 8{,}000$, about a quarter of the available images; applied to the three-seed means it still selects 8,000, by a margin of 0.001.

Crack segmentation saturated earlier. Mask AP50 rose from 0.340 with 500 images to 0.496 with 2,000 and stayed near 0.50 with 4,000 and 8,000 images; with all 11,306 images it was 0.472. In contrast, the AP50 of the boxes around the predicted masks kept rising, from 0.554 with 2,000 images to 0.611 with all of them. The model therefore keeps learning where cracks are, but not their exact outlines, which suggests the ceiling comes from the ambiguity of crack polygons rather than a lack of data (see Discussion).

\begin{table}[!ht]
  \caption{Learning Curve on the Test Split (AP50)}\label{tab:curve}
  \begin{center}
  \small
  \begin{tabular}{rrcccrcc}
    \toprule
    \multicolumn{5}{c}{Detection (YOLO26m)} & \multicolumn{3}{c}{Crack segmentation (YOLO26m-seg)} \\
    \cmidrule(lr){1-5}\cmidrule(lr){6-8}
    Images & Epochs & mAP50 & Pothole & Patch & Images & Mask & Box \\
    \midrule
    500 & 100 & 0.468 & 0.400 & 0.537 & 500 & 0.340 & 0.450 \\
    1,000 & 100 & 0.511 & 0.439 & 0.584 & 1,000 & 0.466 & 0.534 \\
    2,000 & 75 & 0.547 & 0.480 & 0.615 & 2,000 & 0.496 & 0.554 \\
    4,000 & 38 & 0.604 & 0.549 & 0.659 & 4,000 & 0.482 & 0.574 \\
    8,000 & 25 & \textbf{0.651} & 0.602 & \textbf{0.699} & 8,000 & 0.499 & 0.570 \\
    34,316 & 25 & 0.645 & \textbf{0.632} & 0.659 & 11,306 & 0.472 & \textbf{0.611} \\
    \bottomrule
    \multicolumn{8}{l}{\footnotesize Test split: 6,907 images for detection, 1,824 for segmentation. Seed 0; three-seed means in the text.}
  \end{tabular}
  \end{center}
\end{table}

\subsection{Detector Ensemble}
Table~\ref{tab:det} compares the single models and their ensembles, all trained on the same 8,000 images and evaluated with the same matching code (which gives slightly lower AP50 than the training framework's evaluator used in Table~\ref{tab:curve}). The three single models were close (mAP50 0.625--0.637), with YOLO26m best for potholes and RF-DETR best for patches. Fusing the two YOLO26 models gained little (0.641), while fusing YOLO26m with RF-DETR gained more for patches (0.712 against 0.683 for the best single model), consistent with errors being less correlated across model families. The three-model ensemble reached mAP50 0.665, and adding the horizontally flipped frames raised it to 0.678.

A bootstrap over the 41 annotation tasks of the test split, which keeps consecutive frames together, gives the final ensemble gain over YOLO26m as +0.043 mAP50 (95\% CI +0.023 to +0.072): +0.056 (+0.042 to +0.074) for patches and +0.029 ($-0.009$ to +0.082) for potholes. The pothole gain is not significant because the test split has only 411 potholes, concentrated in a few recordings. With thresholds chosen on validation, F1 on the test split rose from 0.599 to 0.611 for potholes and from 0.677 to 0.711 for patches. The ensemble is about three times as expensive as a single model (six forward passes); its processing rate is reported below.

\begin{table}[!ht]
  \caption{Detection on the Test Split, Models Trained on 8,000 Images (AP50 / F1)}\label{tab:det}
  \begin{center}
  \small
  \begin{tabular}{lccc}
    \toprule
    Model & Pothole & Patch & mAP50 \\
    \midrule
    YOLO26s & 0.581 / 0.574 & 0.668 / 0.681 & 0.625 \\
    YOLO26m & 0.598 / 0.599 & 0.676 / 0.677 & 0.637 \\
    RF-DETR Medium & 0.581 / 0.592 & 0.683 / 0.682 & 0.632 \\
    \midrule
    YOLO26s + YOLO26m & 0.594 / 0.578 & 0.688 / 0.694 & 0.641 \\
    YOLO26m + RF-DETR & 0.582 / 0.600 & 0.712 / 0.693 & 0.647 \\
    YOLO26s/m + RF-DETR & 0.611 / 0.600 & 0.719 / 0.708 & 0.665 \\
    \quad + flip TTA & \textbf{0.622 / 0.611} & \textbf{0.734 / 0.711} & \textbf{0.678} \\
    \bottomrule
    \multicolumn{4}{l}{\footnotesize Test split: 6,907 images, 411 potholes, 4,132 patches. Fusion: weighted box fusion}\\
    \multicolumn{4}{l}{\footnotesize (IoU 0.55). F1 at IoU 0.5, with each class's threshold chosen on 1,000 validation images.}
  \end{tabular}
  \end{center}
\end{table}

\subsection{Kilometer-Level Index}
\begin{figure}[htbp]
  \centering
  \includegraphics[width=\linewidth]{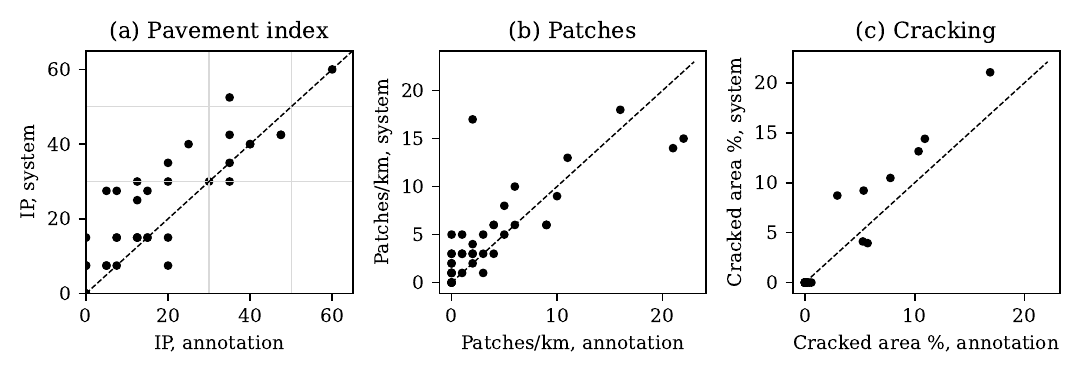}
  \caption{System versus annotation per kilometer on the test set, final rules: (a) pavement index, with condition class limits at 30, 50 and 70; (b) patches per kilometer; (c) cracked-area percentage. Dashed line: perfect agreement.}\label{fig:scatter}
\end{figure}

Table~\ref{tab:km} and Figure~\ref{fig:scatter} compare the system, with the ensemble trained on 8,000 images and the crack model trained on 2,000, with the annotation on the 41 test kilometers. With the final counting rules, the IP differed from the annotation by 6.6 points on average (95\% CI 4.0--9.4), with a bias of $+5.0$ ($+2.1$ to $+8.3$) and a correlation of 0.88; the condition class matched in 88\% of kilometers (79\%--97\%), with a weighted kappa of 0.75. Using the ICM, which weights the IP by 0.7, the mean error is 4.6 points. The positive bias comes from patches (4.9 counted against 4.0 annotated per kilometer) and potholes (0.32 against 0.17). The cracked-area percentage correlated at $r$ = 0.97 with the annotation, and the patch count at $r$ = 0.79.

The counting rules still mattered. With the original lane mask, patches in the opposite lane raised the patch count to 7.4 per kilometer, the IP error to 9.7 and the bias to $+8.7$, and the condition class matched in only 68\% of kilometers. Two-frame confirmation for both classes undercounted patches (1.5 per kilometer) and reversed the bias ($-7.9$). Confirmation for potholes only gave a slightly lower IP error (6.2) and bias ($+2.0$) but removed all potholes, which would make the system blind to the most heavily weighted distress; we did not choose it because the development recording had already shown this.

\begin{table}[!ht]
  \caption{Pavement Index per Kilometer on the Test Set (41 km)}\label{tab:km}
  \begin{center}
  \footnotesize\setlength{\tabcolsep}{3pt}
  \begin{tabular}{lcccc}
    \toprule
     & \textbf{Final rules} & Confirmation & Confirmation & Original \\
     & & for potholes & for all & lane mask$^a$ \\
    \midrule
    IP MAE (95\% CI) & \textbf{6.6} (4.0--9.4) & 6.2 (3.4--9.2) & 9.0 (6.7--11.4) & 9.7 (6.5--13.2) \\
    IP bias (95\% CI) & $+5.0$ ($+2.1$, $+8.3$) & $+2.0$ ($-1.0$, $+5.0$) & $-7.9$ ($-10.8$, $-5.3$) & $+8.7$ ($+5.1$, $+12.7$) \\
    IP correlation & 0.88 & 0.83 & 0.74 & 0.79 \\
    Same condition class & \textbf{88\%} & 88\% & 83\% & 68\% \\
    Weighted kappa, condition & \textbf{0.75} & 0.72 & 0.36 & 0.46 \\
    \midrule
    Potholes/km (annotation 0.17) & 0.32 & 0.00 & 0.00 & 0.34 (0.20) \\
    Patches/km (annotation 4.00) & 4.88 & 4.88 & 1.49 & 7.37 (4.44) \\
    Patches, same level & 51\% & 51\% & 46\% & 41\% \\
    Cracked area \% (annotation 1.63) & 2.07 & 2.07 & 2.07 & 2.40 (1.80) \\
    Cracking, same level & 63\% & 63\% & 63\% & 61\% \\
    \bottomrule
    \multicolumn{5}{l}{\footnotesize Means per km. CI: bootstrap over recordings. Ensemble trained on 8,000 images, crack model on 2,000.}\\
    \multicolumn{5}{l}{\footnotesize $^a$ Without confirmation; the mask also changes the annotated counts, given in parentheses. The}\\
    \multicolumn{5}{l}{\footnotesize narrower mask of the final rules was chosen after inspecting test errors (see Counting Rules).}
  \end{tabular}
  \end{center}
\end{table}

\subsection{Processing Time}
On an NVIDIA RTX 5000 Ada laptop GPU, processing one frame took about 146\,ms: 34\,ms for each YOLO26 detector and 55\,ms for RF-DETR, each including the flipped copy, and 23\,ms for crack segmentation (timed over 1,500 frames of the kilometer-level test, excluding model loading). With 200 frames per kilometer, a kilometer is processed in about 29\,s, or about 120\,km of survey per hour of computation, faster than the 60--80\,km/h at which the survey is filmed. YOLO26m alone (with its flipped copy) plus crack segmentation would take about 57\,ms per frame.

\section{Discussion}\label{sec:discussion}
\textit{A few thousand frames are enough.} With the training budget fixed, detection gained less than 0.01 mAP50 beyond 8,000 frames, and crack segmentation stopped improving at about 2,000. For an agency, this bounds the annotation effort for a new deployment to about 8,000 frames, containing about 500 potholes and 6,000 patches, rather than the hundreds of thousands of images collected in a survey campaign. Two caveats apply. Potholes kept improving with the full set, so roads in worse condition, or a target that weights potholes heavily as the ICM does, may justify more pothole examples rather than more frames in general. And run-to-run variation is not negligible: with three seeds, mAP50 at 8,000 images ranged over 0.020. Hence, the plateau is better read as ``gains below about 0.01 for four times the annotation'' than as an exact saturation point.

\textit{Ensembling helps more than more data.} At 8,000 images the ensemble gained 0.043 mAP50 over YOLO26m, while quadrupling the training set changed YOLO26m by $-0.006$ in the same seed and by $+0.009$ on average over three seeds. Once the learning curve flattens, combining model families is a cheaper way to improve accuracy than annotating more frames, at the cost of more computation per frame. For potholes, both more data and ensembling helped, but neither gain is precisely estimated with 411 test potholes.

\textit{Crack outlines limit segmentation.} The mask AP50 for cracks plateaued near 0.50 and even fell with the full set, while the box AP50 kept rising to 0.611, pointing to crack-outline annotation as the limit. Where an alligator-cracked area ends, or whether a set of nearby cracks is one polygon or several, is a matter of judgment. For the index, this matters less than the AP suggests, because the ICM uses the cracked area per kilometer, aggregated over hundreds of frames, and the cracked-area percentage of the final system correlated at $r$ = 0.97 with the annotation.

\textit{Counting rules matter as much as detectors.} The same detections produced condition agreement between 68\% and 88\% depending on the lane mask and the confirmation rule. Rules that suppress false positives, such as two-frame confirmation, also suppress true objects when the detector is already precise, and they should be set for the detector actually used. Validating per kilometer, not just per image, exposed both effects; a development recording with enough objects of every class, kept separate from the test set, is needed to set these rules without touching the test set.

\textit{The detectors are specific to the camera.} As a transfer check, we applied the final models to 200 frames of DNIT video-library surveys recorded with a different camera, mounting, and resolution (854$\times$480 pixels), in which an annotator marked 14 potholes. Pothole AP50 was 0.002 for YOLO26m and 0.008 for the ensemble, and running the models at higher input resolutions did not help. The learning curve therefore applies to a fixed camera and mounting: an agency that adopts the method should either keep the filming geometry of the training data, as the 2025 resolution's filming requirements encourage, or annotate frames from its own camera and fine-tune the published models on them.

\textit{Thresholds amplify small errors.} Because the patch and pothole levels change at 1, 3, and 6 objects per kilometer, a difference of one patch per kilometer can move a kilometer by one level and the IP by 7.5 points. On a network in worse condition, the same counting error would change more condition classes.

\textit{Part of the disagreement is annotation ambiguity.} Patches with barely visible edges, long patched stretches split differently into objects, and patches at the lane edge are not clear errors on either side. To quantify this ceiling, one of the original annotators re-annotated from scratch, without access to the labels and without supervision, a stratified sample of 300 test frames (100 with potholes, 100 with patches only, 100 with neither; all 24 test recordings). Against the original labels, the re-annotation reached an object-level F1 of 0.66 for potholes and 0.70 for patches (IoU $\geq$ 0.5) and a frame-level Cohen's $\kappa$ of 0.71 and 0.67; most of the potholes it missed were small and distant (recall 0.18 below 32 pixels and 0.70 above 64 pixels, as the square root of the box area) or lay inside patched areas \citep{sdata_dataset}. On the same frames, the ensemble reached 0.69 and 0.70, not different from the human agreement (paired bootstrap over recordings: $+$0.02 [$-$0.04, 0.07] for potholes, 0.00 [$-$0.07, 0.06] for patches). Per-image detection is therefore close to the reproducibility of the annotation, and the remaining kilometer-level errors come as much from the ambiguity of what counts as one object as from the detectors.

\subsection{Limitations}
The dataset and the kilometer-level test come from one concession network in a single Brazilian state and one camera mounting, mostly in good condition, with few potholes; transfer to other roads and agencies remains to be tested. The learning curve uses one run per size below 8,000 images (three seeds at 8,000 and 34,316) and one fixed training budget; a larger budget might shift the saturation point. The choice of ensemble members follows prior challenge solutions and was not tuned on the test split, but we corrected the lane mask after inspecting test errors; we report results with both masks, and the corrected rule should be checked on other roads. The reference is a manual annotation of the same frames, not an independent field survey, so the comparison measures the automatic part of the method, not the camera survey itself. The conservation index (IC) is not addressed. The counting band assumes a flat road and a fixed camera; on steep grades or curves the band covers slightly more or less than 5\,m.

\section{Conclusions}\label{sec:conclusions}
A compact set of annotated action-camera frames is enough to train the detectors behind an automatic pavement index: detection accuracy gained less than 0.01 mAP50 beyond 8,000 frames and crack segmentation stopped improving at about 2,000. An ensemble of two model families with flip test-time augmentation, as used by road-damage challenge winners, added 0.043 mAP50 over the best single model, mostly for patches. Per kilometer, the system reproduced the pavement index with a mean error of 6.6 points and the same condition class in 88\% of 41 held-out kilometers, but only after restricting the counting region to the surveyed lane. We recommend that agencies plan annotation in the thousands of frames, oversample potholes, and validate automatic ICM tools per kilometer, against condition classes, as they are used.

\section*{ACKNOWLEDGMENTS}
We thank the survey teams of Concession\'aria Nova Rota do Oeste for the field data collection and the seven annotators for their work.

\section*{AUTHOR CONTRIBUTIONS}
The authors confirm contribution to the paper as follows: study conception and design: R.F.S.T., V.I.A.M.; data collection: V.I.A.M., M.R.S., J.L.M., S.R.V.B.F., P.E.P.B.; annotation and validation of results: P.E.P.B., R.D.P.D.B., K.A.S.S.; review of the numerical ICM results: R.B.T.F.; software development: R.F.S.T., R.L.S.S.; analysis and interpretation of results: R.F.S.T., R.B.T.F.; draft manuscript preparation: R.F.S.T. All authors reviewed the results and approved the final version of the manuscript.

\section*{DECLARATION OF CONFLICTING INTERESTS}
R.D.P.D.B., P.E.P.B., R.B.T.F., K.A.S.S., V.I.A.M., M.R.S., J.L.M. and R.L.S.S. are affiliated with Concession\'aria Nova Rota do Oeste, which operates the surveyed highway and funded the work through the ANTT Technological Development Resource; S.R.V.B.F. was an employee of the concession during data collection. The authors declared no other potential conflicts of interest with respect to the research, authorship, and/or publication of this article.

\section*{FUNDING}
This work was funded by the Technological Development Resource (RDT) of the National Land Transportation Agency (ANTT), through the research project ``Development of technology to modernize the collection and calculation of the ICM using Artificial Intelligence'' of Concession\'aria Nova Rota do Oeste (ANTT process 50505.012580/2025-31), carried out with the Federal University of Mato Grosso.

\section*{DECLARATION OF GENERATIVE AI USE}
The authors used Claude (Anthropic), through the Claude Code assistant, to write and debug Python scripts for data preparation, training, evaluation, and kilometer-level validation, and to draft and edit parts of the manuscript. The authors ran all code and checked its outputs; all numbers in the manuscript come from these outputs; references were checked against their DOIs or sources, and the authors reviewed the full text and take responsibility for it. No images or figures were produced with generative AI.

\section*{DATA AND CODE AVAILABILITY}
The 8,000-image training subset selected by the learning curve (7,998 after removing two frames without pavement), the validation sample of 1,000 images and the complete test set, with faces and licence plates blurred, are released as the BR-RoadDefects-GoPro dataset on Zenodo under the CC BY 4.0 licence \citep{sdata_dataset}, with the evaluation code; on the anonymized frames, the detection results of Table~\ref{tab:det} change by at most 0.004 AP50. The remaining training images are not public, per the concessionaire's decision. The code is available at \url{https://github.com/raoni-teixeira/br-roaddefects-gopro}.

\end{document}